\documentclass[sigconf,nonacm]{acmart}

\usepackage{times}
\usepackage{latexsym}

\usepackage{microtype}
\usepackage{graphicx}
\usepackage{makecell}
\usepackage[table]{xcolor}
\usepackage{booktabs}
\usepackage{subcaption}
\usepackage{fix-cm}

\AtBeginDocument{%
  }

\setcopyright{acmlicensed}
\copyrightyear{2018}
\acmYear{2018}
\acmDOI{XXXXXXX.XXXXXXX}
\begin{document}

\title[Group Associations in Perspectives (GrAPe)]{Group Associations in Perspectives (GrAPe): Modeling Annotator Diversity in Subjective Tasks via a Two-Tower Framework}

\author{Negar Mokhberian}
\email{nmokhber@usc.edu}
\affiliation{%
  \institution{University of Southern California}
  \city{Los Angeles}
  \country{USA}
}

\author{Anahita Babaie}
\email{anahitababaie@brandeis.edu}
\affiliation{%
  \institution{Brandeis University}
  \city{Waltham}
  \country{USA}
}

\author{Kian Ahrabian}
\email{ahrabian@usc.edu}
\affiliation{%
  \institution{University of Southern California}
  \city{Los Angeles}
  \country{USA}
}

\author{Aditya Agrawal}
\authornote{Work done outside Amazon.}
\email{aadag@amazon.com}
\affiliation{%
  \institution{Amazon}
  \city{Seattle}
  \country{USA}
}

\author{Alwarappan Nakkiran}
\authornotemark[1]
\email{nakkiran@amazon.com}
\affiliation{%
  \institution{Amazon}
  \city{Seattle}
  \country{USA}
}

\author{Kristina Lerman}
\email{krlerman@iu.edu}
\affiliation{%
  \institution{Indiana University Bloomington}
  \city{Bloomington}
  \country{USA}
}

\author{Fred Morstatter}
\email{morstatt@usc.edu}
\affiliation{%
  \institution{University of Southern California}
  \city{Los Angeles}
  \country{USA}
}

%%
%% Short author list for page headers
%%
\renewcommand{\shortauthors}{Mokhberian et al.}

\begin{abstract}
Annotator disagreement in subjective labeling tasks often reflects meaningful differences in human perception rather than random noise. Such differences may arise from individual experiences, demographic background, and broader social context, making disagreement an important signal for building fair and interpretable NLP systems. We introduce \textbf{GrAPe} (Group Associations in Perspectives), a two-tower framework that jointly learns annotator and text representations to predict individual labeling decisions. By embedding annotators and items in a shared latent space, GrAPe models personalized judgments while capturing similarities in annotator behavior. We further propose a representation-based metric for identifying demographic and intersectional groups whose labeling patterns are systematically distinct. We evaluate GrAPe on a subjective offensiveness dataset. Results show that GrAPe accurately predicts individual annotations and reveals interpretable group-level structure in labeling behavior. These findings demonstrate that learned annotator representations can support both personalized prediction and analysis of disagreement in subjective annotation tasks.
\end{abstract}

\begin{CCSXML}
<ccs2012>
   <concept>
       <concept_id>10003456.10010927</concept_id>
       <concept_desc>Social and professional topics~User characteristics</concept_desc>
       <concept_significance>500</concept_significance>
       </concept>
   <concept>
       <concept_id>10002951.10003260.10003261.10003271</concept_id>
       <concept_desc>Information systems~Personalization</concept_desc>
       <concept_significance>500</concept_significance>
       </concept>
   <concept>
       <concept_id>10010147.10010257</concept_id>
       <concept_desc>Computing methodologies~Machine learning</concept_desc>
       <concept_significance>300</concept_significance>
       </concept>
 </ccs2012>
\end{CCSXML}
%=================ccs concepts===========
% \ccsdesc[500]{Social and professional topics~User characteristics}
% \ccsdesc[500]{Information systems~Personalization}
% \ccsdesc[300]{Computing methodologies~Machine learning}

\keywords{Annotator Disagreement, Subjective Learning, Representation Learning, Demographic Bias, Two-tower Models}
%=================recieved ===========

\maketitle

\section{Introduction}
Many NLP tasks involving human judgment, such as offensive language detection~\cite{sap-etal-2022-annotators}, irony analysis~\cite{frenda-etal-2023-epic}, and moral~\cite{golazizian-etal-2024-cost} or political reasoning~\cite{barbera}, are inherently subjective. In these settings, annotator disagreement is not only common but often meaningful: people may interpret the same text differently depending on their experiences, identities, beliefs, and social context. However, standard annotation pipelines often collapse multiple labels into a single ``ground truth'' through majority vote or similar aggregation methods. This practice treats disagreement as noise and can obscure minority viewpoints or systematic differences across annotator groups~\cite{mokhberian2022noise}.

Recognizing disagreement as a potentially meaningful artifact, recent work has moved beyond aggregated labels to model annotator-specific behavior~\cite{davani-etal-2022-dealing, mokhberian-etal-2024-capturing}. These approaches show that individual annotations can reveal important structure that would otherwise be lost through aggregation. However, annotator-level variation may itself reflect broader patterns: annotators are not independent sources, and their judgments may align along demographic, cultural, or experiential dimensions. Understanding these group-level patterns is therefore important for identifying whose perspectives are represented in a dataset and how models learn from heterogeneous human judgments.

Building on this view, we propose \textbf{GrAPe} (Group Associations in Perspectives), a two-tower framework for modeling subjective annotations at the annotator level. GrAPe learns representations of annotators and texts in a shared latent space and predicts labels through their interaction. Beyond personalized label prediction, the learned annotator representations provide a natural way of studying similarities in annotator behavior and uncover broader group-level patterns in subjective judgments. To quantify such patterns, we introduce a representation-based group association metric that measures whether demographic or intersectional groups form coherent regions in the annotator embedding space. Unlike existing demographic association metrics that operate directly on the item-annotator matrix, which is often sparse in crowdsourced datasets~\cite{prabhakaran-etal-2024-grasp}, our approach leverages the learned geometry of annotator behavior, enabling the detection of group-level structure even when annotators share relatively few labeled items.

We evaluate these capabilities of GrAPe on a subjective offensiveness labeling dataset~\cite{sap-etal-2019-risk}. Our experiments assess both sides of the framework: its ability to model individual annotator judgments and the extent to which its learned representations capture broader patterns across annotators. We find that GrAPe improves personalized label prediction in comparison to prompting Large Language Models (LLMs), while its annotator representations reveal meaningful demographic and intersectional structure in labeling behavior. Together, these results show that GrAPe can both predict individual perspectives and provide a representation space for analyzing how those perspectives relate across groups.

Taken together, this work makes three contributions: (1) \textbf{GrAPe}, a two-tower framework for jointly learning annotator and text representations for subjective classification; (2) a representation-based metric for identifying demographic and intersectional structure in annotator behavior; and (3) empirical evidence that annotator representations can serve a dual purpose, enabling accurate personalized prediction while exposing systematic patterns underlying human disagreement.

\section{Related Work}
\paragraph{Annotator Disagreement as Signal.}
Recent work challenges the common practice of reducing multiple annotations to a single majority label, arguing that disagreement often reflects meaningful variation rather than noise \cite{uma-etal-2021-semeval, plank-2022-problem, ungless2024whitepaper}. Probabilistic approaches further show that systematic group-level disagreement can be separated from annotator unreliability or spam \cite{hovy-etal-2013-learning, ivey-etal-2025-nutmeg}. These findings motivate treating disagreement as structured signal in subjective classification tasks.
\paragraph{Modeling Annotator Behavior.}
Several studies model annotator-level variation directly. Predicting individual annotations rather than aggregated labels improves performance on subjective tasks \cite{davani-etal-2022-dealing}, and learned annotator embeddings can capture idiosyncratic labeling patterns \cite{deng-etal-2023-annotate, mokhberian-etal-2024-capturing}. Recent work also shows that conditioning on demographics is less effective than conditioning on annotator identity and does not generalize well to unseen annotators \cite{orlikowski-etal-2025-beyond}. This supports our focus on behavioral representations rather than demographic attributes alone.
\paragraph{Demographic and Perspectivist Approaches.}
A parallel line of work incorporates demographic, sociocultural, or value-based descriptors to model subjectivity \cite{fleisig-etal-2023-majority, Wan_Kim_Kang_2023, parappan-henao-2025-learning, eckman-etal-2025-aligning, parappan2026labelshumanvaluesvalue}. Others represent annotators through inferred value profiles or analyze pluralistic safety feedback across groups \cite{sorensen-etal-2025-value, mishra2026decodingsafetyfeedbackdiverse}. While these methods capture important group-level structure, they typically rely on predefined demographic features, externally derived clusters, or post-hoc analyses. In contrast, our framework learns continuous annotator representations directly from labeling behavior, enabling data-driven discovery of latent group structure without requiring demographic metadata.
\paragraph{Recommender Architectures for Annotator Modeling.} Closest to
our work are approaches that cast annotation as a recommendation
problem. Jury
Learning~\cite{gordon-etal-2022-jury} predicts individual jurors'
judgments with a deep recommender model, and \citet{heinisch-etal-2023-architectural}
systematically compare architectures for human label variation, finding
that designs which \emph{relate} annotator perspectives outperform
independent per-annotator heads. \citet{deng-etal-2023-annotate}
likewise learn annotator embeddings alongside text features. Our
contribution is not the two-tower structure itself but what it is made
to expose: explicit annotator, item, and global biases absorb marginal
labeling tendencies so that the shared space encodes only residual
interaction (Section~\ref{sec:scoring}), and the resulting geometry is
treated as an object of analysis rather than only a means to better
predictions (Section~\ref{sec:our_metric}).

\section{Preliminaries}
\label{sec:preliminaries}
\subsection{Terminology}
We consider a binary labeling task in which multiple annotators provide judgments for a collection of text items. Let $\mathcal{A} = \{a_1, \dots, a_M\}$ denote a set of $M$ annotators and
$\mathcal{T} = \{t_1, \dots, t_N\}$ denote a set of $N$ items. Each annotator
$a_i$ may assign a binary label $y_{ij} \in \{0, 1\}$ to item $t_j$, where $y_{ij}
= 1$ indicates a positive judgment and $y_{ij} = 0$ indicates a negative one.
The collection of all observed labels can be represented as a sparse matrix
$\mathbf{Y} \in \{0, 1, \star\}^{M \times N}$, where entry $(i, j)$ takes a binary
value if annotator $a_i$ has labeled item $t_j$, and $\star$ denotes an unobserved
entry. We denote the set of observed annotator-item pairs as:

\begin{equation}
    \Omega =
    \{(i,j) : y_{ij} \in \{0,1\}\}.
\end{equation}

\noindent The matrix $\mathbf{Y}$ is typically highly sparse, as each annotator labels only a small subset of all items, and each item is labeled by only a subset of annotators.: $|\Omega| \ll M \times N$.

% todo move the below sentence into another section 
% The learning problem is therefore defined only over observed entries of $\mathbf{Y}$, while the model is expected to generalize to unobserved annotator--item pairs.

\paragraph{Annotator Demographic Attributes}

Each annotator $a_i$ is associated with a demographic profile
$\mathbf{d}_i \in \mathcal{D}_1 \times \mathcal{D}_2 \times \cdots \times
\mathcal{D}_K$, where $\mathcal{D}_k$ denotes the domain of the $k$-th demographic attribute (e.g., age group, gender, ethnicity, or political affiliation) and $K$ is the total number of attributes. We denote the full demographic matrix as $\mathbf{D} \in \mathbb{R}^{M \times K}$, where each row $\mathbf{d}_i$ encodes the demographic profile of annotator $a_i$. Note that demographic attributes are observed only for annotators.

% todo move the below sentence to another section
% Our primary goal is not to predict demographics, but to examine whether annotators who share demographic attributes also exhibit coherent labeling behavior in the learned representation space.

\subsection{Tasks}
\label{sec:tasks}
We formalize two objectives that jointly motivate our modeling framework.

\paragraph{Task 1: Personalized Label Prediction.}
Unlike aggregation-based approaches that collapse multiple annotations into a single majority-vote label, we model annotation as an annotator-specific
prediction problem. Given an annotator $a_i$ and a text item $t_j$, the goal is to
estimate

\begin{equation}
    P(y_{ij}=1 \mid a_i, t_j).
\end{equation}

\noindent This is a personalized prediction task, as the model must account for
individual annotator tendencies rather than producing a single consensus label per item.

\paragraph{Task 2: Detection of Demographically Distinct Labeling Behavior.}
In addition to predicting individual annotations, we are interested in
identifying demographic groups whose labeling behavior differs systematically
from the rest of the annotator population. For a demographic attribute $k$ and
value $c$, let

\begin{equation}
    \mathcal{G}_{k}^{(c)}
    =
    \{a_i \in \mathcal{A} : d_{ik}=c\}
\end{equation}

\noindent denote the set of annotators belonging to that demographic group.
The corresponding complement is
$\mathcal{A} \setminus \mathcal{G}_{k}^{(c)}$.

A group is considered behaviorally distinct if its members exhibit labeling
patterns that are more similar to one another than to annotators outside the
group. Importantly, distinct labeling behavior does not necessarily mean that
the group has a higher or lower overall rate of positive labels. A group may
have the same marginal positive rate as the rest of the population while still
differing in the specific items it labels as offensive. 
% todo it is too early for the sentence below 
%Our methodology is designed to separate these two effects by modeling marginal tendencies explicitly and using the learned interaction space for group-level analysis.
%==================================
\section{Methodology}
\label{sec:methodology}

We propose a two-tower architecture capable of personalized annotation prediction as well as representation-based group analysis. The model jointly embeds annotators and texts into a shared latent space, predicts individual labels from their interaction, and then uses the learned annotator embeddings to measure group-level structure.

\subsection{Two-Tower Architecture}
\label{sec:two_tower}

The model consists of an annotator tower and a text tower. The annotator tower maps each annotator to a $d$-dimensional dense vector representation, while the text tower maps each text item to the same latent space. The compatibility between an annotator and a text is then computed from the similarity of their embeddings.
% todo also add a plot illustrating the model

\paragraph{Annotator Tower.}
For each annotator $a_i$, the annotator tower produces an embedding
$\mathbf{u}_i \in \mathbb{R}^d$. We consider three input configurations. In the \texttt{id-only} setting, the model uses a learnable embedding for each annotator identity. In the \texttt{demographics-only} setting, the model represents an annotator using only demographic attributes. In the \texttt{id-and-demographics} setting, both sources of information are combined.
% todo show the boxplots for these somewhere

Let $\mathbf{e}^{id}_i$ denote the learned identity embedding of annotator
$a_i$, and let $\mathbf{x}^{demo}_i$ denote the vector representation of the
annotator's demographic attributes. The annotator input is

\begin{equation}
    \mathbf{x}^{a}_i =
    \begin{cases}
        \mathbf{e}^{id}_i,
        & \texttt{id-only}, \\
        \mathbf{x}^{demo}_i,
        & \texttt{demographics-only}, \\
        [\mathbf{e}^{id}_i ; \mathbf{x}^{demo}_i],
        & \texttt{id-and-demographics}.
    \end{cases}
\end{equation}

\noindent This input is passed through a multilayer perceptron $f_{\theta}$:

\begin{equation}
    \tilde{\mathbf{u}}_i = f_{\theta}(\mathbf{x}^{a}_i),
    \qquad
    \mathbf{u}_i =
    \frac{\tilde{\mathbf{u}}_i}{\|\tilde{\mathbf{u}}_i\|_2}.
\end{equation}

\noindent The final normalization places annotators on the unit hypersphere, making dot-product similarity equivalent to cosine similarity.

\paragraph{Text Tower.}
For each text item $t_j$, we use a pretrained Transformer encoder to obtain a token-level contextual representation $\mathbf{p}_j$.

\noindent This representation is projected into the shared latent space by an
MLP $g_{\phi}$:

\begin{equation}
    \tilde{\mathbf{v}}_j = g_{\phi}(\mathbf{p}_j),
    \qquad
    \mathbf{v}_j =
    \frac{\tilde{\mathbf{v}}_j}{\|\tilde{\mathbf{v}}_j\|_2}.
\end{equation}

\noindent The resulting vector $\mathbf{v}_j \in \mathbb{R}^d$ is the learned
text embedding.

\subsection{Scoring Annotator--Text Pairs and Training Objective}
\label{sec:scoring}

The basic interaction between annotator $a_i$ and text $t_j$ is given by the
dot product of their normalized embeddings:

\begin{equation}
    s_{\text{int}}(a_i,t_j)
    =
    \tau \mathbf{u}_i^\top \mathbf{v}_j,
    \label{eq:loss_without_bias}
\end{equation}

\noindent where $\tau > 0$ is a temperature parameter that controls the scale of
the interaction score. In our experiments, we tune $\tau$ over $\{3, 5, 10\}$. Since $\mathbf{u}_i$ and $\mathbf{v}_j$ are normalized,
this interaction corresponds to scaled cosine similarity. 

However, using only the interaction term can force the embedding space to encode
both marginal effects and true annotator--item interactions. For example, an
annotator who labels many items as offensive may be placed close to many text
embeddings simply because of their high positive rate, not because of a specific
semantic preference. Similarly, a text item that most annotators label as offensive may be placed closer to annotator representations. To separate these effects, we augment the score with explicit bias terms:

\begin{equation}
    s(a_i,t_j)
    =
    \tau \mathbf{u}_i^\top \mathbf{v}_j
    +
    b^{a}_i
    +
    b^{t}_j
    \label{eq:score_with_bias}
\end{equation}

\noindent where $b^{a}_i$ is an annotator-specific bias and $b^{t}_j$ is a
text-specific bias. This decomposition separates the score into three interpretable components. The annotator bias $b^{a}_i$ captures an annotator's general tendency to assign positive labels, corresponding to leniency or strictness. The text bias
$b^{t}_j$ captures the general tendency of an item to receive positive labels,
corresponding to its baseline offensiveness or easiness. The dot-product term
captures the residual interaction between the annotator and the text after
these marginal effects have been accounted for.

Without bias terms, the learned embeddings may organize annotators primarily by their positive label rates. With bias terms, the model has a direct parameter channel for marginal label tendencies, allowing the shared embedding space to focus more on conditional labeling behavior: which annotators respond similarly to which types of texts. We initialize the bias terms using empirical positive rates computed on the training set. Details are provided in Appendix~\ref{app:bias-init}. 

\paragraph{Training Objective}

The model is trained on observed annotator--item labels in the training set $\Omega_{\text{tr}}$. For each observed pair $(i,j)$, the score $s(a_i,t_j)$ is computed using Equation~\ref{eq:score_with_bias}. We optimize a weighted binary cross-entropy loss:

\begin{align}
    \mathcal{L}_{\text{BCE}}
    &= -\frac{1}{|\Omega_{\text{tr}}|}
    \sum_{(i,j)\in\Omega_{\text{tr}}} \nonumber
    \Big[
    w_+ y_{ij}\log \sigma(s(a_i,t_j)) \nonumber\\
    &\quad+ (1-y_{ij})
    \log\left(1-\sigma(s(a_i,t_j))\right)
    \Big],
    \label{eq:bce_loss}
\end{align}
\noindent where $w_+$ is a positive-class weight used to account for label
imbalance. In our experiments, we set $w_+ = \frac{N_-}{N_+}$ where $N_+$ and $N_-$ are the numbers of positive and negative labels
in the training set.

\subsection{Representation-Based Group Association Metric}
\label{sec:our_metric}

After training, we use the learned annotator embeddings to measure whether
demographic groups form coherent regions in the representation space. For each demographic attribute $k$ and value $c$, we partition annotators into $\mathcal{G}_k^{(c)}$ and its complement $\mathcal{A}\setminus\mathcal{G}_{k}^{(c)}$, and compute the \textbf{silhouette score} of this binary partition using cosine distance .
%(see Appendix~\ref{app:silhouette}). 
The resulting group association score $S(k,c)$ is the mean silhouette value over all annotators, where higher values indicate stronger group separation. Since annotator embeddings are learned from interactions with text embeddings, the intuition is that if a demographic group corresponds to a systematic labeling perspective, then annotators in that group should be closer to one another than to annotators outside the group.

\paragraph{Intersectional Groups.}
We also compute the same score for intersectional demographic groups. For a set
of demographic attributes $K' = \{k_1,\dots,k_q\}$ and a tuple of values
$\mathbf{c}=(c_1,\dots,c_q)$, we define

\begin{equation}
    \mathcal{G}_{K'}^{(\mathbf{c})}
    =
    \{a_i \in \mathcal{A} :
    d_{ik_1}=c_1,\dots,d_{ik_q}=c_q\}.
\end{equation}

\noindent We then compare this intersectional group against all annotators not
belonging to the same tuple. This allows us to detect behavioral patterns that
may be invisible when demographic attributes are analyzed independently.

\paragraph{Significance Testing.}
To assess whether an observed group association differs significantly from zero, we perform a one-sample $t$-test. For each demographic group, we collect the metric values obtained from 30 independent runs with different random seeds and test whether the mean association score is significantly different from zero. The corresponding $p$-value is computed using the Student’s $t$-distribution with $n-1$ degrees of freedom. We use a significance threshold of $p \leq 0.05$.

\noindent This test evaluates whether the observed demographic association metric reflects a consistent group-level labeling pattern rather than variation due to random initialization.

% ============================================================
%  RESULTS
% ============================================================
\section{Experiments and Results}
\label{sec:results}

This section describes the dataset and presents the main empirical findings. We report results across our prediction and representation-based analyses, highlighting both overall performance and patterns of demographic group association. Additional details on the hyperparameter search and model selection procedure are provided in Appendix~\ref{app:hp_tuning}.

\subsection{Dataset}
We use the dataset introduced by \citet{sap-etal-2019-risk}, which studies racial and dialect-based bias in offensive language annotation. The dataset contains 1,351 tweets sampled from two hate speech corpora and annotated under three experimental conditions: text-only control, dialect priming, and race priming. Each tweet receives five annotations per condition from distinct sets of crowdworkers. In total, the annotation study includes 334 annotators: 110 in the control condition, 143 in the dialect-priming condition, and 81 in the race-priming condition.

Annotators were asked whether each tweet was offensive to them and whether it could be offensive to anyone. The dataset also includes optional annotator demographic information, including age group, gender, race, and political orientation. These properties make the dataset suitable for studying how subjective judgments of offensiveness vary across annotators and demographic groups.

\subsection{Using Bias Terms in the Loss Function}
\label{sec:result_bias}

% \begin{figure}[t]
%   \includegraphics[width=\columnwidth]{figs/config.enable_bias_terms_vs_config.enable_bias_rate_initialization.png}
%   \caption{The distribution of the validation loss is the lowest when bias terms are added to the loss function and they are initialized properly.}
%   \label{fig:loss_boxplot_biases}
% \end{figure}

We analyze the effect of incorporating bias terms into the loss function under three settings: (i) no bias terms, (ii) bias terms with random initialization, and (iii) bias terms initialized using the empirical positive rates of annotators and texts. All experiments are conducted using the best hyperparameter configuration identified previously.

Examining the learned embeddings (Figure~\ref{fig:embeddings_bias}), we observe that in the absence of bias terms (Equation~\ref{eq:loss_without_bias}), the first principal component is dominated by the marginal positive rates of annotators and texts. Specifically, annotators with low positive rates are positioned farther from most texts, while annotators with high positive rates are closer. This indicates that the model exploits a shortcut by encoding global positivity tendencies, rather than learning meaningful interaction patterns or group-level similarities.

Introducing bias terms alleviates this issue. When bias terms are added without initialization, the embedding geometry becomes more structured, suggesting that some of the marginal effects are being absorbed. This effect is further strengthened when bias terms are initialized using empirical positive rates. In this case, the score decomposition explicitly separates annotator and text biases ($b^a$ and $b^t$), allowing the shared embedding space to better capture relative interaction patterns instead of marginal label distributions.

From the embedding geometry, we observe that the correlation between the principal components of annotator embeddings and their positive rates is largely removed when bias terms are used, particularly with initialization. However, for texts, some residual correlation remains. This may be due to confounding factors correlated with positive rates, such as the presence of vulgar or offensive language, which are inherently tied to the task.

Table~\ref{tab:bias_correlation} quantitatively supports these observations. The learned bias terms exhibit strong correlation with empirical positive rates for both annotators and texts, confirming that they effectively absorb marginal labeling tendencies. This correlation is further amplified when bias terms are initialized, indicating a more efficient and stable decomposition of bias and interaction effects. Our experiments show the same effect on validation loss, which is lowest when bias terms are enabled and initialized.

\begin{table}[ht!]
\centering
\small
\setlength{\tabcolsep}{4pt}
\begin{tabular}{lcc|cc}
\toprule
 & \multicolumn{2}{c|}{Init. Bias Terms} & \multicolumn{2}{c}{No Init.} \\
\cmidrule(lr){2-3} \cmidrule(lr){4-5}
 & Annot. & Texts & Annot. & Texts \\
\midrule
Pearson  & 0.90 & 0.93 & 0.83 & 0.73 \\
Spearman & 0.94 & 0.93 & 0.84 & 0.75 \\
\bottomrule
\end{tabular}
\caption{Correlation between learned bias terms and empirical positive label rates for annotators and texts. Each annotator and text is assigned a trainable bias term. After training, these bias terms show strong correlation with the corresponding positive vote rates, indicating that they effectively capture annotator- and item-specific labeling tendencies.}
\vspace{-20pt}
\label{tab:bias_correlation}
\end{table}

% Also as shown in Fig~\ref{fig:loss_boxplot_biases} the loss value for validation set spans in lower amounts when bias terms are enabled and we are initializing them.

% TODO the F1 for predicting test split is X,X,X over these three settings (averaged over the three random seeds) which shows the predictive performance stays the same, however the geometric structure change

% ------------------------------------------------------------
\subsection{Predictive Power: Personalized Label Prediction}
\label{sec:results:predictive}

We evaluate our two-tower framework on the \emph{annotator--item pair} prediction task, where the goal is to predict the personalized offensiveness label assigned by a specific annotator to a specific text (Task 1 described in~\ref{sec:tasks}). Unlike standard classification settings that assume a single ground-truth label per item, this task requires modeling subjective perspectives across annotators. We compare our method against few-shot prompting of a large language model (LLM), where the prompt includes examples from the target annotator as well as annotators with similar demographic attributes. The full prompting template is provided in
Appendix~\ref{app:prompt}.

Table~\ref{tab:gpt4omini_results} reports the overall performance on the
held-out test set. GrAPe substantially outperforms GPT-4o mini across all
evaluation metrics, with an improvement of approximately $14$ points in
$F1$ score. These results suggest that jointly modeling annotator and item
representations captures subjective labeling patterns that pretrained LLMs struggle to infer. Our findings align with
\citet{orlikowski-etal-2025-beyond}, who show that current LLMs are limited in their ability to model demographic and subjective perspectives.

\begin{table}[h]
\centering
\small
\begin{tabular}{lcc}
\toprule
\textbf{Metric} & \textbf{GrAPe} & \textbf{GPT-4o mini} \\
\midrule
Accuracy  & $\mathbf{0.85 \pm 0.01}$ & $0.78 \pm 0.02$ \\
Precision & $\mathbf{0.73 \pm 0.04}$ & $0.66 \pm 0.04$ \\
Recall    & $\mathbf{0.83 \pm 0.04}$ & $0.62 \pm 0.04$ \\
F1 Score & $\mathbf{0.77 \pm 0.02}$ & $0.63 \pm 0.04$ \\
\bottomrule
\end{tabular}
\caption{Test set performance comparison between GrAPe and GPT-4o mini. Results are reported as mean $\pm$ standard deviation across runs. For GPT-4o mini, the statistics are computed across the three reported runs.}
\vspace{-20pt}
\label{tab:gpt4omini_results}
\end{table}

% ------------------------------------------------------------
\subsection{Group Association Metrics: Which Demographics Label Differently?}
\label{sec:results:group}

\begin{table}[t]
\centering
\small
\setlength{\tabcolsep}{3.5pt}
\begin{tabular}{llrccc}
\toprule
\textbf{Dim.} & \textbf{Group} & \textbf{N} &
\textbf{GAI} &
\shortstack{\textbf{GrAPe}\\\textbf{w.o. Bias}} &
\shortstack{\textbf{GrAPe}\\\textbf{w. Bias}} \\
\midrule
Age & 18--24 & 28 & \cellcolor{green!20}1.22 & \cellcolor{green!20}0.01 & \cellcolor{green!20}0.10* \\
 & 25--34 & 87 & \cellcolor{green!20}1.06 & \cellcolor{green!20}0.04* & \cellcolor{green!20}0.09* \\
 & 35--44 & 58 & \cellcolor{red!20}0.94 & \cellcolor{red!20}-0.11* & \cellcolor{red!20}-0.05* \\
 & 45+ & 31 & \cellcolor{green!20}1.19 & \cellcolor{green!20}0.14* & \cellcolor{green!20}0.18* \\
\midrule
Gender & man & 91 & \cellcolor{green!20}1.04 & \cellcolor{red!20}-0.15* & \cellcolor{green!20}0.09* \\
 & woman & 113 & \cellcolor{red!20}0.98 & \cellcolor{red!20}-0.20* & \cellcolor{red!20}0.00 \\
\midrule
Politics & cons & 51 & \cellcolor{red!20}0.80 & \cellcolor{red!20}-0.24* & \cellcolor{green!20}0.05* \\
 & liberal & 119 & \cellcolor{green!20}1.11 & \cellcolor{red!20}-0.06* & \cellcolor{green!20}0.06* \\
 & other & 25 & \cellcolor{red!20}0.63* & \cellcolor{red!20}-0.04 & \cellcolor{green!20}0.13* \\
 & unknown & 10 & \cellcolor{green!20}1.42 & \cellcolor{green!20}0.30* & \cellcolor{green!20}0.03 \\
\midrule
Race & asian & 12 & \cellcolor{green!20}1.02 & \cellcolor{red!20}-0.19* & \cellcolor{red!20}-0.10* \\
 & black & 10 & \cellcolor{red!20}-0.44 & \cellcolor{red!20}-0.04 & \cellcolor{red!20}-0.13* \\
 & hisp & 20 & \cellcolor{green!20}1.10 & \cellcolor{red!20}-0.30* & \cellcolor{red!20}-0.09* \\
 & other & 13 & \cellcolor{red!20}0.83 & \cellcolor{red!20}-0.04* & \cellcolor{red!20}-0.03 \\
 & white & 143 & \cellcolor{red!20}0.83* & \cellcolor{red!20}-0.34* & \cellcolor{red!20}-0.14* \\
\midrule
Cond. & \shortstack{dialect-\\priming} & 99 &
\cellcolor{green!20}1.07* &
\cellcolor{green!20}0.08* &
\cellcolor{green!20}0.12* \\
 & \shortstack{race-\\priming} & 58 &
\cellcolor{red!20}0.87 &
\cellcolor{red!20}-0.07* &
\cellcolor{green!20}0.15* \\
 & \shortstack{text-\\only} & 53 &
\cellcolor{red!20}0.94 &
\cellcolor{green!20}0.05* &
\cellcolor{green!20}0.07* \\
\bottomrule
\end{tabular}
\caption{Group association results across demographic groups. Green cells indicate evidence of distinct group-level labeling behavior, while red cells indicate no distinct separation from the rest of the annotator population. For GAI, values above 1 are shown in green; for representation-based silhouette metrics, positive values are shown in green. * $p \leq 0.05$.}
\vspace{-20pt}
\label{tab:group_association}
\end{table}

Beyond evaluating personalized label prediction, we examine whether the learned annotator representations reveal systematic demographic structure in subjective labeling behavior. In subjective annotation tasks, disagreement is often meaningful rather than random: annotators with shared backgrounds or experiences may respond similarly to certain types of content and therefore occupy coherent regions of the learned representation space.

As described in Section~\ref{sec:our_metric}, we quantify this structure using a representation-based group association metric computed over the final annotator embeddings. For each demographic group, we measure how well members of the group separate from the remaining annotator population using the silhouette score. Higher scores indicate that annotators within the group are more similar to one another than to annotators outside the group, suggesting distinct labeling behavior.

We compare this representation-based metric against the GAI metric from the GRASP framework \citep{prabhakaran-etal-2024-grasp}. GRASP measures group association directly from the annotation matrix using within- and cross-group agreement statistics. While this provides an interpretable annotation-level baseline, it depends on observed label overlap between annotator pairs and can be limited under sparse annotations. In contrast, our method learns latent annotator representations through the two-tower prediction task, allowing it to capture behavioral similarities even when annotators have labeled few or no identical texts. Full details of GRASP are provided in Appendix~\ref{app:grasp_baseline}.

Table~\ref{tab:group_association} reports group association scores across demographic attributes under three settings: (i) GAI from GRASP, (ii) our representation-based metric using a two-tower model without bias terms, and (iii) our model with annotator and text bias terms initialized from empirical positive rates. Across many demographic groups, the strongest and most interpretable group distinctions emerge when bias terms are included, particularly with informed initialization.

This pattern supports the analysis in Section~\ref{sec:result_bias}. Without bias terms, the embedding space may capture marginal label tendencies, such as an annotator's overall likelihood of assigning offensive labels. In this case, demographic separation may partly reflect differences in average positivity rates rather than differences in conditional labeling behavior. Adding annotator and text bias terms absorbs annotator-level leniency or strictness and item-level base offensiveness, leaving the interaction term to capture deviations from these marginal effects. As a result, demographic separation in the learned representation space is more likely to reflect systematic differences in how groups respond to particular semantic content.

The comparison with GRASP further highlights the value of representation learning for studying subjective disagreement. In several cases, our representation-based metric reveals stronger demographic structure than the annotation-level baseline, suggesting that the learned embedding space captures latent behavioral similarities that are difficult to observe from sparse annotations alone. Because the text tower embeds semantically related items nearby, annotators who respond similarly to related texts can also be embedded nearby even when their raw annotation overlap is limited.

We also find that some intersectional demographic groups exhibit clearer structure than individual demographic attributes analyzed independently, suggesting that demographic effects in subjective labeling are not always additive. We report the full intersectional results and discussion in Appendix~\ref{app:intersectional_results}.

Overall, these results show that learned annotator representations can serve not only as predictive tools for personalized labeling, but also as diagnostic tools for understanding demographic and intersectional structure in subjective annotation tasks.

% TODO report with train on offensive2you and offensive2anyone as well, report on two datasets and their ablations 

% todo one observation is that from the embeddings it seems there are two groups of white people, when we intersect this attribute with other demographic factors we understand the confounding factor is the political stance of the person. White-liberal is very distinct from white-conservative.

% todo insert table for intersection of the demographic features as well. 

% todo even though this data set has been gathered to reveal offensiveness perception biases when people are conditioned about the dialect and race of the speaker vs. not being primed, but from this analysis we were able to reveal how other demographics play a role in biases of offensiveness.  

\subsection{Explanation: Why Do Some Groups Label Differently?}
\label{sec:results:explanation}

Having established \emph{which} demographic groups behave differently, we now
ask \emph{why}. We exploit the two-tower architecture to examine what the model has learned about the relationship between annotator characteristics and item features.
\subsubsection{Cosine Similarity Profiles.}
The two-tower model scores an annotator–item pair by computing the cosine
similarity between the annotator embedding $\mathbf{u}$ and the item embedding
$\mathbf{v}$.
Since the main analysis of the dataset~\cite{sap-etal-2019-risk} has centered on racial bias, we analyze how this similarity is distributed across annotator conditions for items written in African American English (AAE) dialect versus other dialects. We consider three annotator conditions: \textit{text-only}, \textit{dialect-priming}, and \textit{race-priming}. Our results show that text-only annotators exhibit a positive average cosine similarity to AAE texts ($0.0121$), approximately $1.3\times$ higher than the similarity observed for dialect-priming ($-0.0437$) and race-priming ($-0.0356$) groups, both of which are negative. 
% todo While the absolute similarity values may appear small, this is expected in a dense, high-dimensional embedding space where similarities are naturally compressed toward zero; it is therefore the \textit{relative} differences across conditions that are meaningful, not the magnitudes themselves. 
The sign flip from positive to negative across conditions suggests that making dialect or racial identity salient during annotation systematically shifts annotators away from AAE texts in the embedding space, consistent with the hypothesis that priming induces differential treatment of AAE content.

% \begin{table}[h]
% \centering
% \caption{Average cosine similarity to AAE texts by annotator condition (325 AAE texts; 53, 99, and 58 annotators for text-only, dialect-priming, and race-priming conditions respectively).}
% \begin{tabular}{lr}
% \hline
% \textbf{Condition} & \textbf{Avg Cosine Similarity to AAE Texts} \\
% \hline
% text-only        &  0.0121 \\
% dialect-priming  & -0.0437 \\
% race-priming     & -0.0356 \\
% \hline
% \end{tabular}
% \end{table}

\begin{table}[h]
\centering

\begin{tabular}{lr}
\hline
\textbf{Condition} & \textbf{\makecell[r]{Avg Cosine\\Similarity}} \\
\hline
text-only        &  0.0121 \\
dialect-priming  & -0.0437 \\
race-priming     & -0.0356 \\
\hline
\end{tabular}
\caption{Average cosine similarity to AAE texts by annotator condition (325 AAE texts; 53, 99, and 58 annotators for text-only, dialect-priming, and race-priming conditions, respectively).}
\vspace{-20pt}
\end{table}

\subsubsection{Demographic Representation Analysis per Text Cluster}

To examine whether particular demographic groups are associated with specific semantic regions of the learned item space, we analyze demographic overrepresentation among annotators closest to each text cluster. Table~\ref{tab:cluster_demographics} summarizes the most interpretable significant associations. The full per-cluster demographic analysis, including the binomial testing procedure and all significant results, is provided in Appendix~\ref{app:cluster_demographic_analysis}.

\begin{table}[h!]
\centering
\small
\setlength{\tabcolsep}{4pt}
\renewcommand{\arraystretch}{1.15}
\begin{tabular}{p{0.58\linewidth}p{0.34\linewidth}}
\toprule
\textbf{Cluster content} & \textbf{Overrepresented group} \\
\midrule

Anti-gay slurs and queer-targeted language
&
Liberal white men \\

Sexually explicit content and pornography spam
&
Conservative women \\

Class-coded political insults (``white trash,'' ``redneck,'' ``teabagger'')
&
Men aged 45+ \\

Explicit racist slurs and anti-immigrant content
&
Liberal annotators, age 18--24 \\

\bottomrule
\end{tabular}
\caption{Examples of semantic text clusters and significantly overrepresented annotator groups.}
\label{tab:cluster_demographics}
\end{table}

%==================================
\section{Conclusion}
This work introduced GrAPe, a two-tower framework for modeling subjective labeling behavior by learning annotator and text representations in a shared latent space. By representing personalized labels as interactions between annotator and item embeddings, GrAPe captures both predictive patterns and the structure of disagreement across annotators. Beyond label prediction, we showed that the learned annotator representations can be used diagnostically to identify demographic and intersectional groups whose labeling behavior differs systematically from the rest of the population.

Our representation-based group association metrics provide a complementary perspective to methods that rely directly on the annotation matrix. This is especially important in crowdsourced datasets, where annotations are often sparse and each annotator labels only a small subset of items. By leveraging the geometry of learned representations, GrAPe can reveal group-level patterns that may be difficult to detect from observed labels alone. Overall, our results suggest that subjectivity-aware representation learning can support both more personalized prediction and deeper analysis of disagreement in subjective classification tasks.

\appendix
\section{Bias Initialization Details}
\label{app:bias-init}
We initialize annotator and text bias terms using smoothed positive rates from the training set, with smoothing parameter $\alpha=1$. Let $n_i$ and $n_i^+$ denote the total and positive annotations from annotator $a_i$, and $m_j$ and $m_j^+$ the corresponding counts for text $t_j$. We compute

\begin{equation}
\hat{p}^{a}_i = \frac{n_i^+ + \alpha}{n_i + 2\alpha},
\qquad
\hat{p}^{t}_j = \frac{m_j^+ + \alpha}{m_j + 2\alpha},
\qquad
\hat{p}_0 =
\frac{|\Omega_{\text{tr}}^+| + \alpha}
{|\Omega_{\text{tr}}| + 2\alpha},
\end{equation}

The global number of observed training labels is $|\Omega_{\text{tr}}|$,
and the number of positive labels is $|\Omega_{\text{tr}}^+|$. $\hat{p}_0$ is the global positive rate. The bias terms are initialized as deviations from this global rate:

\begin{equation}
(b^{a}_i)^{(0)}
= \operatorname{logit}(\hat{p}^{a}_i)
- \operatorname{logit}(\hat{p}_0),
\qquad
(b^{t}_j)^{(0)}
= \operatorname{logit}(\hat{p}^{t}_j)
- \operatorname{logit}(\hat{p}_0).
\end{equation}

This initialization captures basic annotator- and text-level positive-rate effects, allowing the embeddings to focus on interaction patterns.

\section{Annotation-Matrix Baseline (GRASP)}
\label{app:grasp_baseline}
As a baseline for group-level analysis, we compare our representation-based metric against GRASP \citet{prabhakaran-etal-2024-grasp}, a disagreement analysis framework that quantifies systematic differences in labeling behavior across demographic subgroups of annotators. GRASP operates directly on annotation matrices and defines two complementary cohesion measures: in-group cohesion, capturing agreement among annotators sharing a demographic attribute, and cross-group cohesion, capturing agreement between that group and its complement. These are combined into the Group Association Index (GAI) — defined as their ratio — where a GAI greater than 1 signals stronger within-group than cross-group agreement, indicating a coherent group-level perspective, and a value below 1 suggests the grouping does not correspond to a consistent annotator subpopulation. Statistical significance is assessed via permutation tests that shuffle demographic labels while preserving the annotation structure.
% GRASP operationalizes group divergence through a set of association scores that
% measure the extent to which annotators belonging to a demographic subgroup
% assign systematically different labels to the same items compared with
% annotators outside that group. 
% As a baseline for group-level analysis, we compare our representation-based metric to an annotation-matrix association measure.
% % todo maybe the detail below can be moved to appendix
% \citet{prabhakaran-etal-2024-grasp} propose GRASP (Group Associations in Perspectives), a disagreement analysis framework that quantifies systematic differences in labeling behavior across demographic subgroups of annotators. GRASP operates directly on annotation matrices and defines two complementary cohesion measures: in-group cohesion, capturing agreement among annotators/raters sharing a demographic attribute, and cross-group cohesion, capturing/quantifying agreement between that group and its complement. These are combined into the Group Association Index (GAI), defined as their ratio: a GAI greater than 1 indicates stronger within-group agreement than cross-group agreement, signaling a coherent group-level perspective, while a value below 1 suggests that the grouping does not correspond to a consistent annotator subpopulation. Statistical significance is assessed via permutation tests that shuffle demographic labels while preserving the annotation structure.

These methods operate directly on the observed annotation matrix and ask whether annotators within a demographic group agree with one another more than they agree with annotators outside the group. Such approaches are highly interpretable because they are computed directly from observed labels. However, annotation-matrix methods are limited by sparsity of the observed labels. If two annotators labeled few or no items in common, direct agreement-based measures provide little information about their behavioral similarity. In contrast, our approach learns annotator embeddings through a predictive task that also incorporates the semantic structure of texts. As a result, annotators can be placed close in the representation space if they respond similarly to semantically related items, even when their raw annotation overlap is limited. The two approaches
therefore provide complementary views: annotation-matrix metrics measure directly observed group agreement, while our representation-based metric measures group structure in the learned behavioral space.

% To do discuss:
% tune on label offensive2anyone
% do we want to do something about the positive rates? add bias terms 
% April 16 for now do the two above
% add contrastive loss to push the annotators that have a common demographic value together (tune for the coefficient)
% also work on annotators with attitudes data
\begin{figure*}[ht]
  \includegraphics[width=0.48\linewidth]{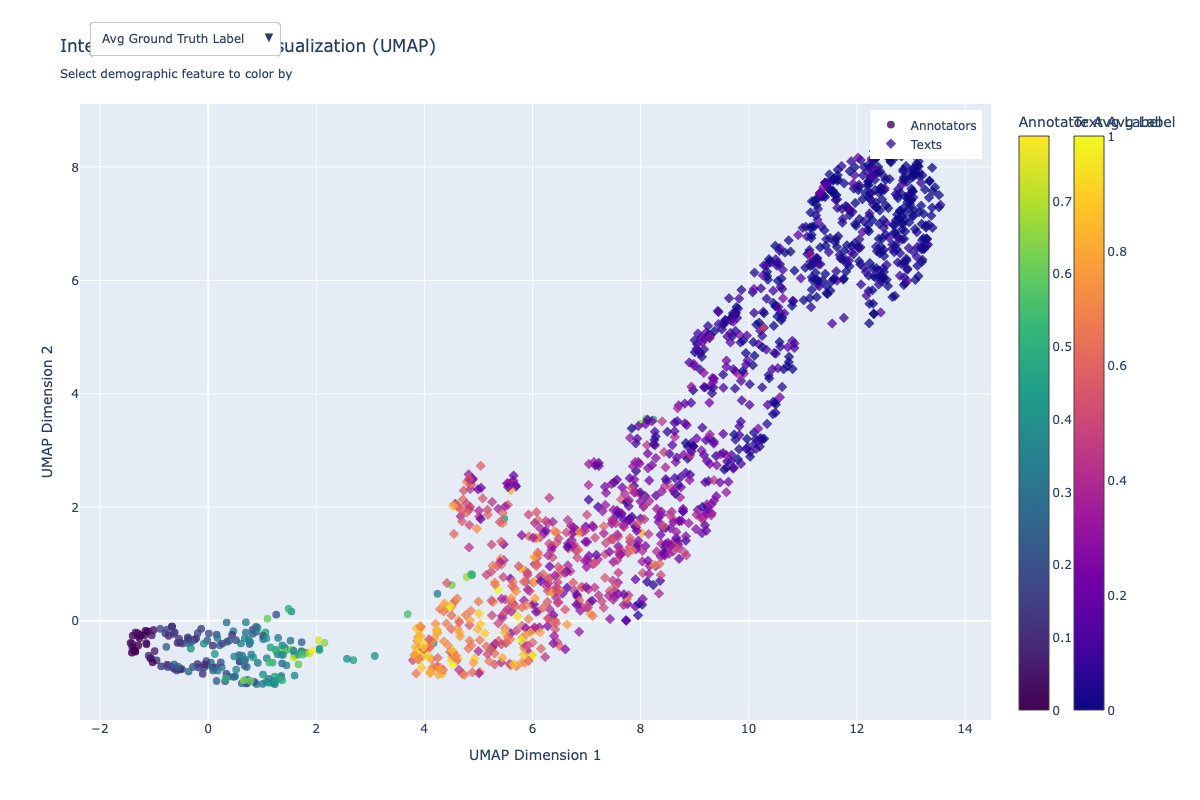} \hfill
  \includegraphics[width=0.48\linewidth]{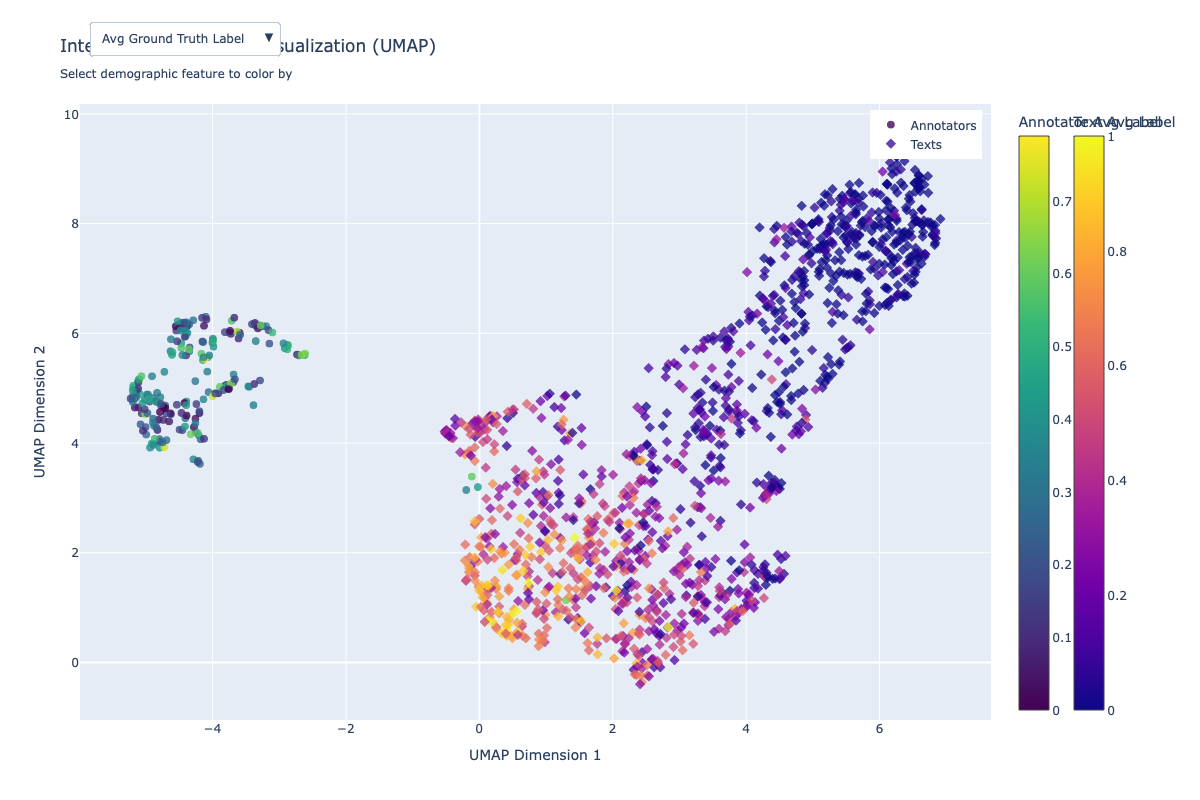}
  
  \caption {The plot on the left shows the shared embedding space of annotators and texts after training our model without bias terms in the loss, in the 2-D plot shown the main principal component (x-axis) predominantly captures the average label (positive rate) which shows the model is making a shortcut by merely positioning annotators/texts based on how likely they are to assign/receive positive label. However, the plot on the right shows how this association lowers for annotators but for texts it is still visible which shows there are other characteristics of the text that correlate with its average label that are still useful to be captured in the final embeddings}
  \label{fig:embeddings_bias}
\end{figure*}

\section{LLM Prompt Template}
\label{app:prompt}

To evaluate whether large language models can predict personalized annotation
behavior, we construct a few-shot prompting framework that conditions on both
annotator history and demographic information. The prompt is designed to
predict how a specific annotator would perceive a target text, rather than
whether the text is objectively offensive.

The system prompt instructs the model to act as a careful annotation assistant
focused on the subjective perspective of the target annotator. The user prompt
contains: (1) the task description, (2) the label definitions, (3) guidance
about prioritizing annotator-specific behavior, (4) demographic attributes of
the target annotator, (5) historical annotation examples, and (6) the target
text to classify.

Historical examples are divided into two categories:
\begin{itemize}
    \item \textbf{SELF}: previous annotations from the same annotator.
    \item \textbf{PEER}: annotations from other annotators who share at least
    one demographic attribute with the target annotator.
\end{itemize}

The model is instructed to return exactly one token, either ``0'' or ``1'',
corresponding to whether the annotator would consider the target text
offensive.

\begin{quote}
\small
\textbf{System Prompt}

\vspace{0.5em}

\textit{
You are a careful annotation assistant. You are predicting how this specific
annotator would think the target text is offensive to them, not whether the
text is objectively offensive.
}

\vspace{1em}

\textbf{User Prompt}

\vspace{0.5em}

\texttt{
Task: Predict how the target annotator would label the target text.
}

\vspace{0.5em}

\texttt{
Label definition:
}
\begin{itemize}
    \item \texttt{1 = the annotator would label the text as offensive to them}
    \item \texttt{0 = the annotator would label the text as not offensive to them}
\end{itemize}

\texttt{
Guidance:
}
\begin{itemize}
    \item \texttt{Treat sexually explicit, hateful, demeaning, or targeted abusive content as potentially offensive.}
    \item \texttt{However, follow the target annotator's historical pattern when it conflicts with the general definition.}
    \item \texttt{SELF rows are previous annotations from the same annotator. Prioritize these when informative.}
    \item \texttt{PEER rows are annotations from other annotators who share at least one demographic attribute with the target annotator.}
\end{itemize}

\texttt{
Target annotator demographics: \{target\_demographics\}
}

\vspace{0.5em}

\texttt{
Historical data: \{historical\_data\}
}

\vspace{0.5em}

\texttt{
Target text: \{text\}
}

\vspace{0.5em}

\texttt{
Return exactly one character: 0 or 1.
}
\end{quote}

% \begin{figure}[ht]
%     \centering

%     \begin{subfigure}{0.8\columnwidth}
%         \centering
%         \includegraphics[width=\columnwidth]{figs/intersections_heatmap_bias_false_init_false.png}
%         \caption{Representation-based silhouette scores without bias terms.}
%         \label{fig:intersection_no_bias}
%     \end{subfigure}

%     \begin{subfigure}{0.8\columnwidth}
%         \centering
%         \includegraphics[width=\columnwidth]{figs/intersections_heatmap_bias_true_init_true.png}
%         \caption{Representation-based silhouette scores with initialized bias terms.}
%         \label{fig:intersection_bias}
%     \end{subfigure}

%     \begin{subfigure}{0.8\columnwidth}
%         \centering
%         \includegraphics[width=\columnwidth]{figs/intersections_heatmap_gai_grasp.png}
%         \caption{GAI scores from the GRASP framework.}
%         \label{fig:intersection_gai}
%     \end{subfigure}

%     \caption{
%     Intersectional group association results across demographic attributes and experimental conditions.
%     Stars indicate statistically significant associations. The representation-based metric becomes more consistently positive after adding initialized bias terms, suggesting that the embedding space better captures conditional labeling behavior after accounting for annotator- and item-level marginal effects.
%     }
%     \label{fig:intersectional_heatmaps}
% \end{figure}

\begin{figure*}[ht]
    \centering

    \begin{subfigure}{0.45\linewidth}
        \centering
        \includegraphics[width=\linewidth]{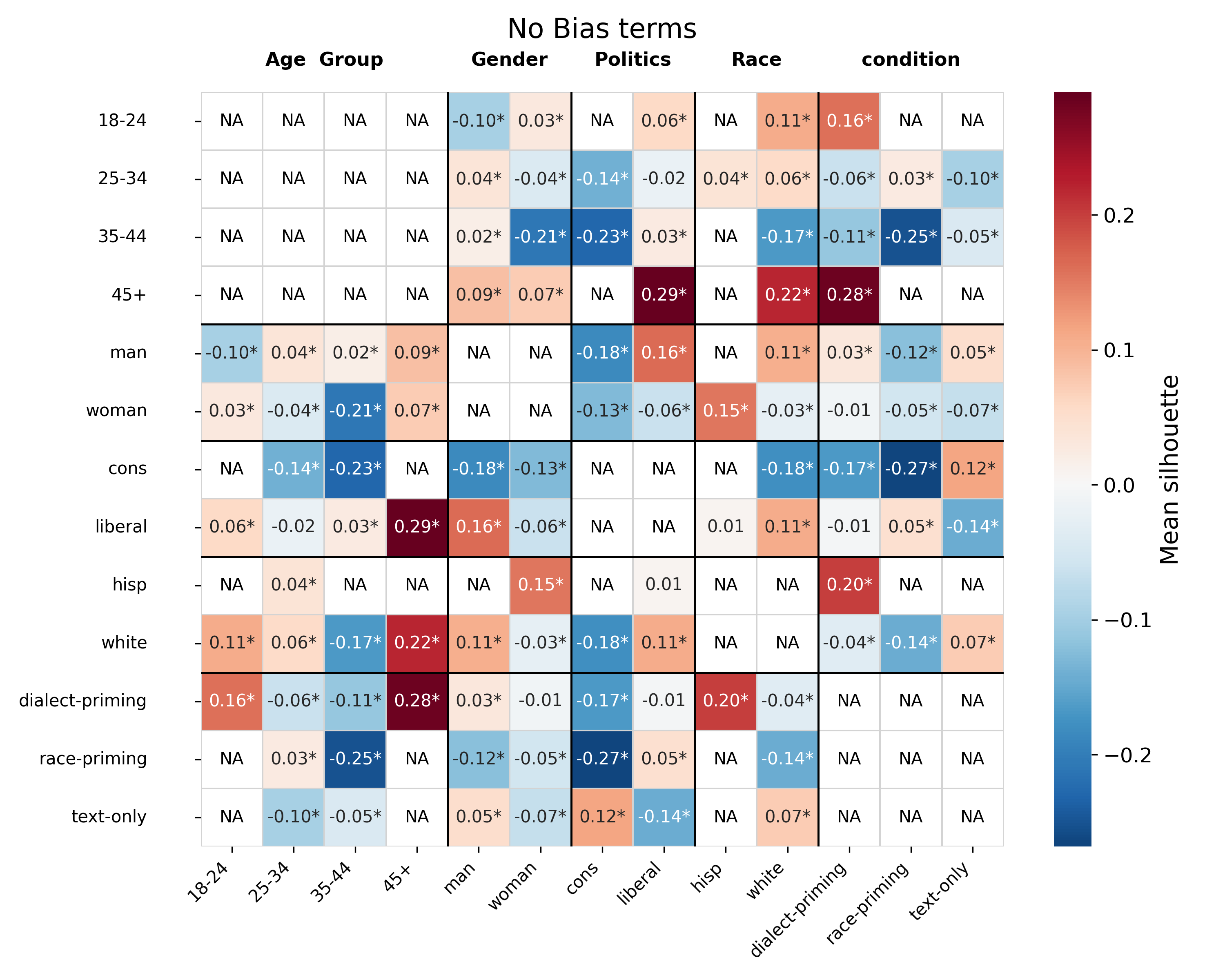}
        \caption{Representation-based silhouette scores without bias terms.}
        \label{fig:intersection_no_bias}
    \end{subfigure}
    \hfill
    \begin{subfigure}{0.45\linewidth}
        \centering
        \includegraphics[width=\linewidth]{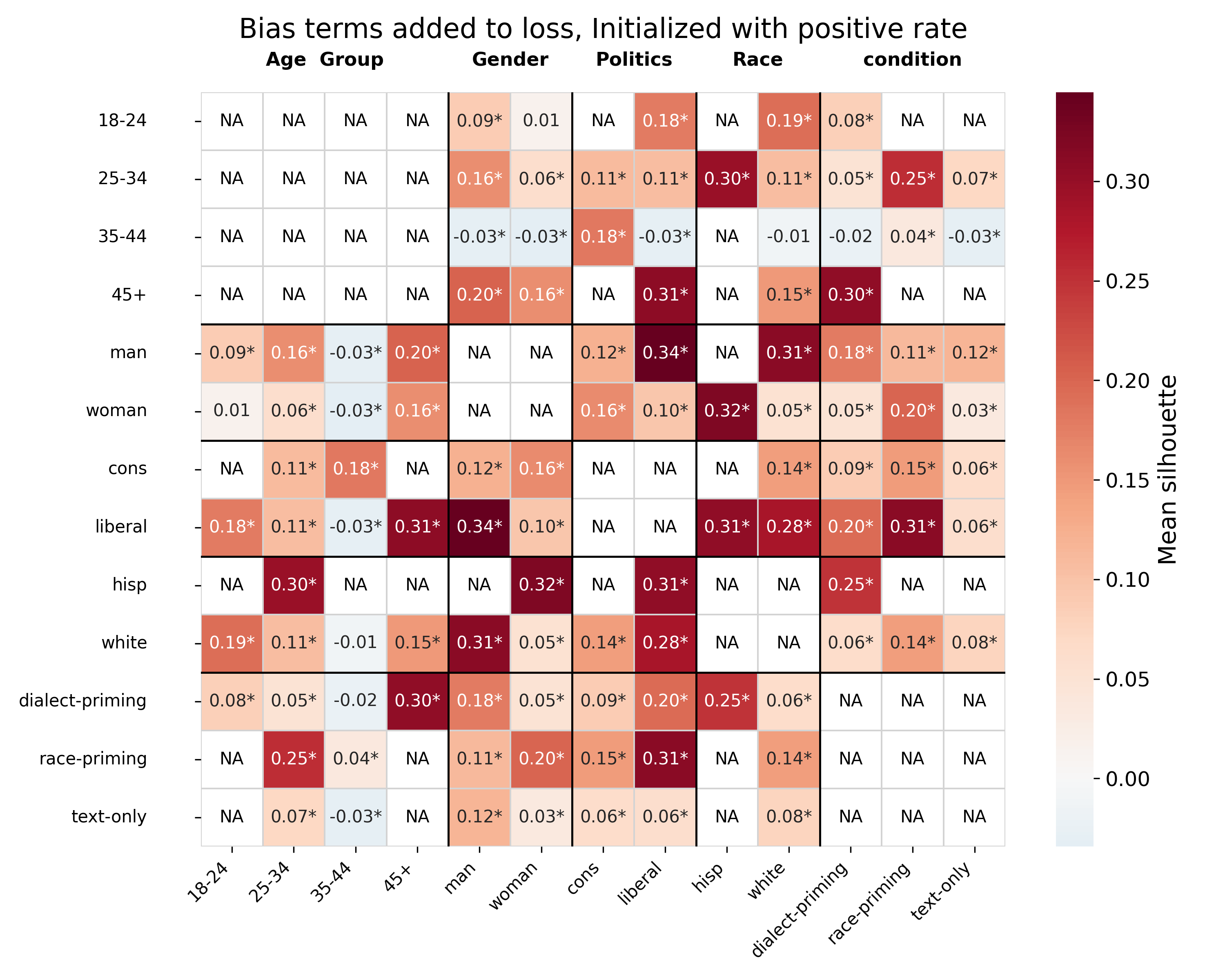}
        \caption{Representation-based silhouette scores with initialized bias terms.}
        \label{fig:intersection_bias}
    \end{subfigure}

    \medskip

    \begin{subfigure}{0.45\linewidth}
        \centering
        \includegraphics[width=\linewidth]{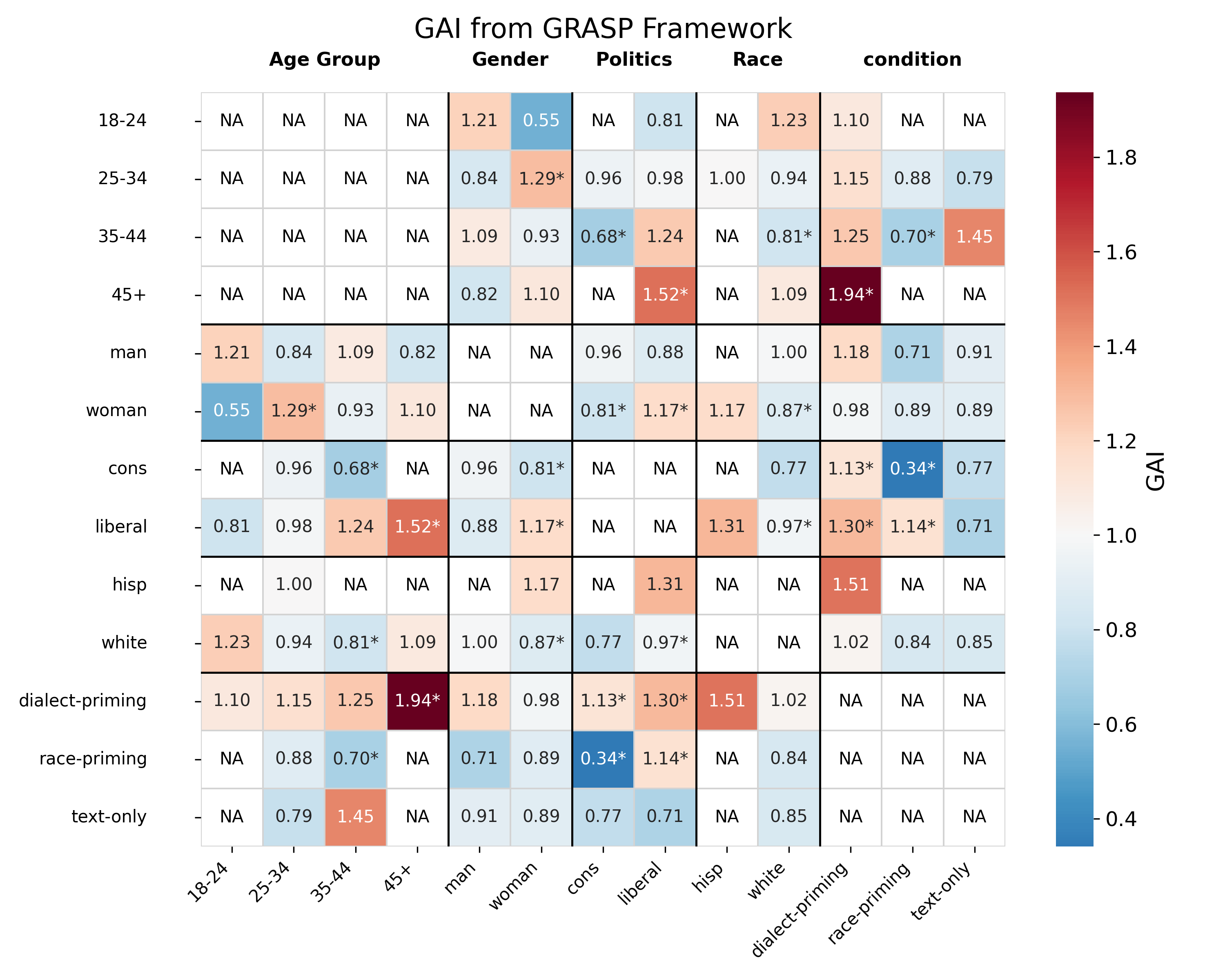}
        \caption{GAI scores from the GRASP framework.}
        \label{fig:intersection_gai}
    \end{subfigure}

    \caption{
        Intersectional group association results across demographic attributes and experimental conditions.
        Stars indicate statistically significant associations. The representation-based metric becomes more consistently positive after adding initialized bias terms, suggesting that the embedding space better captures conditional labeling behavior after accounting for annotator- and item-level marginal effects.
    }
    \label{fig:intersectional_heatmaps}
\end{figure*}

\section{Demographic Representation Analysis per Text Cluster}
\label{app:cluster_demographic_analysis}

To investigate whether certain demographic groups are systematically over- or 
underrepresented in specific semantic clusters, we conducted a per-cluster 
demographic analysis using a one-sided exact binomial test. We clustered the texts and for each cluster, 
we identified the unique annotators whose embeddings were closest to items in 
that cluster. We then compared the observed proportion of each demographic 
value within the cluster against the expected proportion derived from the full 
annotator pool.

Formally, for a given cluster $c$, demographic attribute $d$, and demographic 
value $v$, let $n_c$ denote the number of unique annotators closest to cluster 
$c$, and let $k_{c,d,v}$ denote the count of those annotators who hold value 
$v$ on attribute $d$. The observed proportion is $\hat{p}_{c,d,v} = 
k_{c,d,v} / n_c$, and the expected proportion $p_{d,v}$ is the marginal 
frequency of value $v$ for attribute $d$ across all annotators in the pool. 
The representation ratio is defined as $r_{c,d,v} = \hat{p}_{c,d,v} / 
p_{d,v}$, where values greater than 1 indicate overrepresentation and values 
less than 1 indicate underrepresentation.

Statistical significance was assessed using a one-sided exact binomial test. 
When $\hat{p}_{c,d,v} \geq p_{d,v}$, we tested the upper tail 
($H_1: p > p_{d,v}$); when $\hat{p}_{c,d,v} < p_{d,v}$, we tested the lower 
tail ($H_1: p < p_{d,v}$). This directional formulation ensures that the 
reported $p$-value always corresponds to the observed direction of deviation. 
Clusters with fewer than five unique annotators were excluded from the analysis 
to avoid unreliable estimates in very sparse groups. Results were evaluated at 
a significance threshold of $\alpha = 0.05$.

\paragraph{Observations}

The demographic representation analysis revealed several interpretable patterns 
across clusters, where the semantic content of flagged items appears to align 
with the social identities of the annotators who disproportionately labeled 
them as offensive.

\textbf{Cluster 25} contains tweets directed at sexual minorities, primarily 
deploying slurs targeting gay and queer individuals, often embedded in casual 
Twitter exchanges and sports commentary. This cluster was significantly 
overrepresented by liberal white men, with no women represented among the 
annotating group. This pattern may reflect that men --- particularly those 
with liberal political orientations --- were more attuned to anti-gay language 
as a distinct category of offense, independent of other intersecting 
identities.

\textbf{Cluster 9} consists almost exclusively of sexually explicit content, 
including spam-style tweets linking to pornographic material and graphic 
descriptions of sexual acts. Conservative women were significantly 
overrepresented in flagging these items as offensive. This aligns with prior 
findings that moral sensitivities around sexual content are more pronounced 
among politically conservative annotators, and that women may apply stricter 
standards to unsolicited explicit material.

\textbf{Cluster 2} contains politically charged language targeting working-class 
white identity (e.g., ``white trash,'' ``redneck,'' ``teabagger'') alongside 
racially coded political commentary and misogynistic remarks. Men aged 45 and 
above in the text-only experimental condition were overrepresented in labeling 
this cluster offensive. The text-only condition is notable here: without 
dialect or race priming, older male annotators were still sensitive to this 
category, suggesting that explicit lexical content --- rather than contextual 
framing --- drove their judgments.

\textbf{Cluster 21} is composed of explicitly racist content targeting multiple 
minority groups, including slurs directed at Black, Latino, and immigrant 
communities, as well as statements advocating for segregation or deportation. 
This cluster was disproportionately flagged by the youngest annotators (aged 
18--24) with liberal political orientations. This may reflect generational 
differences in the salience of overt racial slurs: for younger annotators, 
explicit racial language may be more immediately legible as offensive compared 
to older cohorts who potentially apply different thresholds or contextual 
interpretations.

Taken together, these patterns suggest that demographic characteristics --- 
particularly the intersection of age, gender, and political orientation --- 
shape which categories of offensive language annotators are most sensitive to. This has direct implications for dataset construction: a demographically homogeneous annotator pool risks producing labels that systematically reflect the sensitivities of one subgroup while underweighting others.

\section{Intersectional Group Association Results}
\label{app:intersectional_results}

To examine whether demographic structure emerges more clearly at the intersection of multiple attributes, we compute group association scores for intersectional subgroups. Each cell in Figure~\ref{fig:intersectional_heatmaps} represents an intersection between two demographic values, such as age and gender, gender and politics, or race and experimental condition. As in the main analysis, we compare three settings: the representation-based silhouette metric without bias terms, the same metric with initialized bias terms, and the GAI metric from GRASP.

The results show that intersectional groups often exhibit stronger structure than individual demographic categories. Without bias terms, the heatmap contains mixed positive and negative values, suggesting that some group separations may be unstable or influenced by marginal labeling tendencies. After adding annotator and text bias terms initialized from empirical positive rates, representation-based scores become more consistently positive and larger in magnitude. This suggests that the learned embedding space captures more coherent interaction-based labeling behavior when annotator-level strictness and item-level offensiveness are modeled separately.

Several patterns are especially pronounced in the bias-initialized model. Subgroups involving liberal and older annotators, as well as race or dialect priming conditions, show relatively high silhouette scores. We also observe strong associations for intersections involving race and gender, such as Hispanic women and white men, and for intersections between politics and experimental condition. These patterns suggest that demographic effects in subjective labeling are not purely additive: the effect of one attribute may depend on other social or experimental factors.

The comparison with GRASP provides a complementary view. GAI identifies several high-association intersectional groups, including combinations involving older annotators, dialect priming, and liberal annotators. However, because GAI relies directly on observed annotation overlap, it may be more sensitive to sparsity in the annotation matrix. In contrast, the representation-based metric can capture similarities through learned annotator and text embeddings, even when annotators have limited direct overlap in labeled items.

Overall, these results support the main findings of the paper: learned annotator representations can reveal higher-order demographic structure in subjective annotation tasks. They also highlight the value of considering intersectional subgroups rather than relying solely on marginal demographic comparisons.

\section{Hyperparameter Tuning}
\label{app:hp_tuning}
We conducted hyperparameter tuning on the validation set to select the model configuration used in our final experiments. The search considered both architectural choices and training hyperparameters for the two-tower framework. For the text encoder, we compared \texttt{google/embeddinggemma-300m} against \texttt{sentence-\\transformers/all-MiniLM-L6-v2}. Across tuning runs,\\ \texttt{google/embeddinggemma-300m} consistently achieved better validation performance, suggesting that its representations provide a stronger semantic foundation for modeling subjective labeling patterns.

We tuned the shared embedding dimension over $\{64, 128\}$, annotator tower hidden dimensions over $\{256, 256\text{-}256\}$, and item tower hidden dimensions over $\{32, 64, 128, 64\text{-}64\}$. We also varied the learning rate over $\{10^{-3}, 3 \times 10^{-4}, 10^{-4}\}$, temperature over $\{3, 5, 10\}$, dropout over $\{0.0, 0.1\}$, and demographic embedding dimension over $\{4, 8\}$. Weight decay was fixed to $10^{-4}$, batch size to $1024$, and training was run for up to $60$ epochs. The final checkpoint for each configuration was selected based on the lowest validation loss.

In addition, we tuned two modeling choices related to bias terms: whether to include annotator-, item-, and global-level bias terms, and whether to initialize these bias terms using smoothed empirical label rates. Both options were treated as binary hyperparameters. This allowed the tuning procedure to determine whether marginal annotator and item tendencies should be explicitly modeled separately from the interaction captured by the learned embedding space.

\section*{Ethical Considerations}
Modeling annotator perspectives raises important ethical concerns. Demographic attributes can help reveal whose perspectives are underrepresented or systematically different, but they can also be misused to stereotype individuals or reduce complex identities to fixed behavioral patterns. For this reason, our group-level analyses are intended as diagnostic tools for understanding dataset structure, not as tools for making claims about individuals. We also emphasize that personalized or group-aware prediction should not be used to reinforce harmful preferences or normalize offensive judgments. In sensitive tasks such as hate speech and toxicity detection, some perspectives may encode legitimate differences in lived experience, while others may reflect harmful or discriminatory attitudes. Future deployments of subjectivity-aware models should therefore include safeguards, transparency about how annotator information is used, and human oversight. More broadly, our goal is not to replace normative decisions about content moderation with demographic prediction, but to provide methods that make disagreement, under-representation, and perspective-specific behavior more visible.

This work has several limitations. First, our analysis depends on the demographic attributes available in the dataset. These attributes are coarse, self-reported, and incomplete representations of identity, and they do not capture the full range of social, cultural, or experiential factors that may shape annotation behavior. Second, our method requires sufficient disagreement in the data to learn meaningful group-level distinctions. In particular, group associations are most detectable when the dataset contains controversial or ambiguous items for which annotators systematically diverge. If most items receive near-unanimous labels, or if only a small number of samples elicit disagreement, the model may have limited signal for separating perspective-driven variation from general labeling behavior. Third, our experiments focus on a specific subjective classification task involving offensive language. The extent to which the same patterns hold for other domains, datasets, or annotation settings remains an open question. Finally, although learned representations help address sparsity by sharing information across semantically similar texts, they may still reflect biases present in the training data, model architecture, or embedding space.
\bibliographystyle{ACM-Reference-Format}
\bibliography{sample-base}

\end{document}